\documentclass[11pt]{article}
\usepackage[margin=1in]{geometry}
\usepackage{amsmath,amssymb,amsthm,bm}
\usepackage{mathptmx}
\usepackage{graphicx,booktabs,multirow}
\usepackage[table]{xcolor}
\usepackage{cite}
\usepackage[font=small,labelfont=bf,labelsep=period]{caption}
\usepackage{microtype}
\usepackage[hidelinks]{hyperref}
\definecolor{oursbg}{HTML}{FFF1E3}
\definecolor{gaingreen}{HTML}{1E8F4E}

\newcommand{\gain}[1]{\textcolor{gaingreen}{\textbf{\scriptsize$\blacktriangle$\,#1}}}
\definecolor{headbg}{HTML}{E9EDF2}
\newcommand{\hdr}{\rowcolor{headbg}}

\newcommand{\method}{CroSS}
\newtheorem{proposition}{Proposition}
\usepackage[most]{tcolorbox}
\definecolor{boxframe}{HTML}{E8740C}\definecolor{boxback}{HTML}{FFF6EC}\definecolor{bestbg}{HTML}{FFD9B3}
\newtcolorbox{keybox}{enhanced, breakable=false, colback=boxback, colframe=boxframe, boxrule=0.6pt, arc=2pt,
  left=3pt, right=3pt, top=1pt, bottom=1pt, before skip=6pt, after skip=6pt}

\begin{document}

\title{Each Camera Teaches the Other: Cross-Sensor Feature Prediction for Semi-Supervised Visible-Infrared Perception}

\author{Prashant Pandey\\[2pt]
\normalsize Indian Institute of Technology Delhi\\
\normalsize \texttt{getprashant57@gmail.com}}

\date{}

\maketitle
\thispagestyle{empty}

\begin{abstract}
Labeling paired visible and infrared images is slow and costly. Semi-supervised learning eases this burden, yet current frameworks learn from unlabeled pairs
only through task predictions such as pseudo-labels, and overlook a simple fact: the two images are pixel-aligned
views of the same scene. We propose Cross-Sensor Supervision (CroSS), a training-only objective that turns this
alignment into a dense, label-free target. At aligned locations, the features of each sensor learn to predict the
teacher's features of the other sensor, whether or not a confident pseudo-label exists there. We show that, when the
two sensors' noise is independent given the scene, this objective separates into an irreducible sensor-specific term
and a term that only the shared scene content can lower. A complementary contrastive term organizes pseudo-labeled regions by class. Added to three
semi-supervised frameworks, CroSS improves semantic segmentation on FMB in every setting, by up to 0.87 points of
mean intersection-over-union, and object detection on M3FD by 0.86 points of average precision at 50\% overlap, with
no change to the deployed network.
\end{abstract}


\section{Introduction}
Visible cameras struggle at night, in glare and in smoke, while infrared (IR) cameras sense heat but
lose texture and color. Platforms that must work around the clock therefore increasingly carry both, and benchmarks
such as MFNet~\cite{mfnet}, FMB~\cite{fmb} and M3FD~\cite{m3fd} show that combining the two improves
perception~\cite{rtfnet,cmx}. What holds this back is annotation. Labeling a single urban image at the pixel level
takes more than 1.5\,h~\cite{cityscapes}, and IR images, with their weak texture, are harder still.

Semi-supervised learning (SSL) is built for exactly this situation. Teacher--student methods with weak-to-strong
consistency now reach high accuracy from a few percent of labels, both for segmentation~\cite{unimatch,unimatchv2}
and for detection~\cite{ubteacher,softteacher,mixpl}. Applied to a sensor pair, however, they treat the pair as one
input, and the unlabeled data reach the network only through its own predictions. Semi-supervised visible--IR
methods share this design: they combine mutual learning with modality-specific augmentation~\cite{spidermesh},
enforce consistency on multispectral video~\cite{semimv}, make mean teachers robust to missing
modalities~\cite{m3l}, supervise unlabeled pairs with a fused teacher's consensus pseudo-labels~\cite{act}, or
transfer labels from an annotated modality to an unannotated one~\cite{dodsa}. Cross-modal
distillation~\cite{crossmodaldistill,heatnet} passes the outputs or features of an already \emph{trained} network to
another modality, and contrastive multiview coding~\cite{cmc} aligns whole views. None of these semi-supervised
methods uses the registration itself as a feature-level target, so an unlabeled pair teaches the network only
through predictions that confidence thresholds discard wherever they are unreliable.

\begin{figure*}[t]\centering
\includegraphics[width=\textwidth]{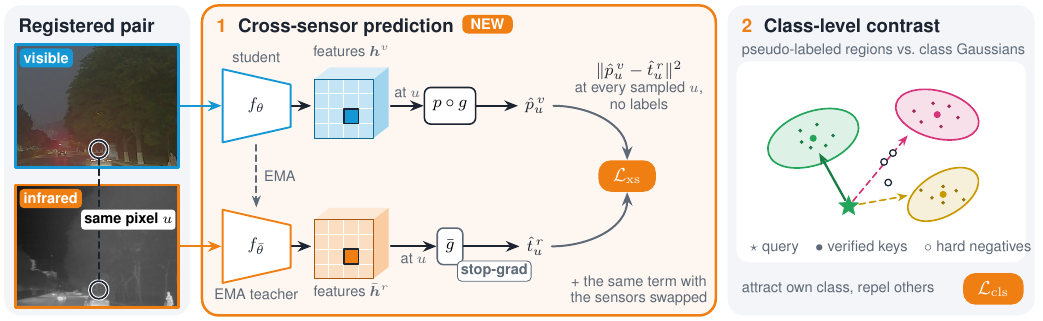}
\caption{\textbf{Overview of \method.} \textbf{(1)}~The new component (orange): at an aligned cell $u$ (the same pixel in both images), the
student's prediction $\hat p^{\,v}_u$ from the visible image is regressed onto the EMA teacher's target $\hat t^{\,r}_u$
from the IR image, which receives no gradient; the swapped term is added. No labels are used. \textbf{(2)}~Pseudo-labeled
regions are attracted to their class Gaussian and repelled by other classes and mined hard negatives. Both terms are
removed after training.}
\label{fig:method}
\end{figure*}

\method{} closes this gap (Fig.~\ref{fig:method}). Its central term, \emph{cross-sensor prediction}, asks the student
features of one sensor to predict the teacher features of the other at aligned locations. It follows the predictive
idea of BYOL and I-JEPA~\cite{byol,ijepa}, but applies it densely and across sensors. Because the target is a feature
rather than a label, it needs neither annotations nor negatives, and it does not depend on pseudo-label confidence. A
second term contrasts pseudo-labeled regions with Gaussian class summaries~\cite{jcl} built from teacher-verified
keys of both sensors. Our contributions are:
\begin{itemize}
\item A dense, bidirectional and label-free cross-sensor prediction objective that turns sensor registration into
supervision for SSL, including at the locations that pseudo-labeling discards.
\item An analysis showing that, when the two sensors' noise is independent given the scene, the objective splits into
an irreducible sensor-specific term and a term that only the shared scene content can lower
(Proposition~\ref{prop:decomp}).
\item Consistent gains for three SSL frameworks at no inference cost, reaching \textbf{65.03 mIoU} on FMB with
10\% of the labels and \textbf{+0.86 AP$_{50}$} on M3FD on average (up to +1.42 against a checkpoint-matched run),
measured with leakage-free block splits and a single test evaluation per run, with all code and logs released.\footnote{Code, splits and logs: \url{https://github.com/anony3319/Cross/}; demo with every test
frame: \url{https://anony3319.github.io/cross_demo/}.}
\end{itemize}

\section{Method}
\subsection{Setup}
Each sample is a registered pair $x=(x^{v},x^{r})$ of a visible and an IR image, taken from a small labeled set
$\mathcal{D}_l$ or a large unlabeled set $\mathcal{D}_u$. The SSL framework supplies a student $f_\theta$, its own
loss $\mathcal{L}_{\mathrm{base}}$ and, in most cases, a teacher $f_{\bar\theta}$ that tracks the student as an
exponential moving average (EMA), $\bar\theta\leftarrow\alpha\bar\theta+(1-\alpha)\theta$. UniMatch has no such
teacher, so \method{} adds one for its targets. We minimize
\begin{equation}
\mathcal{L}=\mathcal{L}_{\mathrm{base}}+w_{\mathrm{xs}}\,\mathcal{L}_{\mathrm{xs}}+w_{\mathrm{cls}}\,\mathcal{L}_{\mathrm{cls}},
\label{eq:total}
\end{equation}
where both new terms use small heads that are discarded after training.

\subsection{Cross-sensor prediction}
Let $\bm{h}^{m}$ and $\bar{\bm{h}}^{m}$, $m\in\{v,r\}$, be the student and teacher encoder features of sensor $m$ on
a common spatial grid. The student passes its features through a projection $g$ and a predictor $p$, each made of two
$1{\times}1$ convolutions, and the teacher uses the EMA copy $\bar g$ of $g$. With L2 normalization
$\mathrm{n}(\cdot)$, the student's prediction and the teacher's target at cell $u$ are
$\hat{p}^{m}_u=\mathrm{n}(p(g(\bm{h}^{m}_u)))$ and $\hat{t}^{m}_u=\mathrm{n}(\bar g(\bar{\bm{h}}^{m}_u))$; the target
receives no gradient. For a set $\Omega$ of aligned cells sampled uniformly over the valid image area,
\begin{equation}
\begin{aligned}
\mathcal{L}_{\mathrm{xs}}={}&\frac{1}{2|\Omega|}\sum_{u\in\Omega}\Big(\big\|\hat{p}^{v}_u-\hat{t}^{r}_u\big\|^2+\big\|\hat{p}^{r}_u-\hat{t}^{v}_u\big\|^2\Big)\\
&+\frac{\beta}{2}\sum_{m\in\{v,r\}}\frac{1}{d}\sum_{j=1}^{d}\max\!\big(0,1-\sigma_j(z^{m})\big),
\end{aligned}
\label{eq:xs}
\end{equation}
where $\sigma_j$ is the standard deviation, over the sampled cells of a batch, of dimension $j$ of the projections
$z^{m}=g(\bm{h}^{m})$; this hinge prevents collapse~\cite{vicreg}. With the slow teacher and the normalized space,
it keeps the objective stable without negatives.

\subsection{What cross-sensor prediction learns}\label{sec:theory}
Let $s$ denote the scene, that is, the objects, materials and geometry that both sensors observe. Each image adds its
own nuisance, such as glare for the visible camera or thermal noise for the IR camera, which we idealize as
conditional independence, $x^{v}\perp x^{r}\mid s$. Consider the visible-to-IR term of \eqref{eq:xs} at an
aligned location $u$, with student features $h=h(x^{v})$, an arbitrary predictor $\phi$ (standing for $p\circ g$
followed by normalization) and the fixed teacher target $t=\hat t^{r}_u$, which is a function of $x^{r}$. Let
$m(s)=\mathbb{E}[t\mid s]$ be the part of the target that the scene determines.

\begin{keybox}
\begin{proposition}\label{prop:decomp}
If $x^{v}\perp x^{r}\mid s$, then for every encoder $h$ and predictor $\phi$,
\begin{equation}
\mathbb{E}\|\phi(h)-t\|^{2}=\underbrace{\mathbb{E}\|t-m(s)\|^{2}}_{\text{independent of }h,\,\phi}
+\;\mathbb{E}\|m(s)-\phi(h)\|^{2},
\label{eq:decomp}
\end{equation}
and the minimum over $\phi$ equals $\mathbb{E}\|t-m(s)\|^{2}+\mathbb{E}\,\|m(s)-\mathbb{E}[m(s)\mid h]\|^{2}$.
\end{proposition}
\end{keybox}
\begin{proof}
Write $\phi(h)-t=(\phi(h)-m(s))-(t-m(s))$ and expand. The first factor of the cross term is a function of
$(s,x^{v})$, and by conditional independence $\mathbb{E}[t\mid s,x^{v}]=\mathbb{E}[t\mid s]=m(s)$, so the cross
term vanishes after conditioning on $(s,x^{v})$. The second term is a mean-squared error in predicting $m(s)$ from
$h$, minimized by $\phi(h)=\mathbb{E}[m(s)\mid h]$.
\end{proof}

The first term of \eqref{eq:decomp}, the variance of the IR target's own nuisance, is beyond any student's reach.
The second can vanish only if $m(s)$ is almost surely a function of $h$, so the visible features are pushed to encode
the scene content that determines the IR representation, and vice versa. Unlike pseudo-labels, this pressure acts at
every sampled location, whatever the teacher's confidence. The variance term and the EMA teacher prevent the trivial
solution of a constant target~\cite{byol,vicreg}. The analysis assumes exact registration.

\subsection{Class-level contrast guided by pseudo-labels}
Queries $q$ are L2-normalized projections of student features of class regions. In segmentation, they are windows of
32--128 pixels and single feature cells (up to 256 per class, each at least 90\% covered by one class) on the decoder
features, labeled by the ground truth or by teacher pseudo-labels with confidence $\geq0.95$. In detection, they are
region-of-interest (RoI) features of ground-truth boxes and of pseudo boxes with score $\geq0.7$. Keys come only from
verified regions: in segmentation, ground-truth regions on which the teacher agrees with the label for at least
90\% of the pixels, embedded from the fused features and from each sensor alone so that every class is summarized as
both cameras see it; in detection, boxes that the teacher classifies as their label. Each class queue
$\mathcal{E}_c$ is summarized by a Gaussian $\mathcal{N}(\mu_c,\Sigma_c)$, and bounding the expected InfoNCE
loss~\cite{moco} over these Gaussians with Jensen's inequality~\cite{jcl} gives, for a query of class $c^{+}$,
\begin{equation}
\begin{aligned}
\mathcal{L}_{\mathrm{cls}}(q)&=\log\!\Big[e^{s_{c^{+}}(q)}+\Psi\!\sum_{\eta\neq c^{+}}e^{s_{\eta}(q)}\Big]-\frac{q^\top\mu_{c^{+}}}{\tau},\\
s_{c}(q)&=\frac{q^\top\mu_{c}}{\tau}+\frac{\lambda}{2\tau^{2}}\,q^\top\Sigma_{c}\,q ,
\end{aligned}
\label{eq:cls}
\end{equation}
with temperature $\tau$ and weights $\Psi$ and $\lambda$. For each pair of classes, we draw hard negatives from the
negative class's Gaussian, restricted to the region between the two classes' mutually closest keys, and use their
mean and covariance in the negative terms, in the spirit of~\cite{mochi}; all covariances are shrunk toward a scaled
identity. A region is used only if its relative size exceeds a class-specific threshold
$\Gamma_c\leftarrow\mathrm{clip}_{[0,1]}\big(\Gamma_c+a_n(|P_{c,\Gamma}|/|P_c|-\Lambda)\big)$,
$a_n=a_0(1+n)^{-0.6}$, a stochastic approximation~\cite{robbinsmonro} that keeps a fraction $\Lambda$ of each class's
regions, so small classes stay represented without hand-tuned thresholds.

\subsection{Integration}\label{sec:integration}
\textbf{Segmentation.} UniMatch uses a two-stream DeepLabV3+~\cite{deeplabv3p} (ResNet-101), and UniMatch~V2
a DINOv2-S encoder~\cite{dinov2} shared by the sensors with a DPT head~\cite{dpt}. We keep
each framework's fusion and decoder and compute $\mathcal{L}_{\mathrm{xs}}$ on 64 aligned encoder cells per image,
over the labeled images and the weak views of the unlabeled ones. For $\mathcal{L}_{\mathrm{cls}}$, unreliable
pixels act as additional negatives~\cite{u2pl}.

\textbf{Detection.} We apply $\mathcal{L}_{\mathrm{xs}}$ to the deepest stage (C5) of each sensor and
$\mathcal{L}_{\mathrm{cls}}$ to the RoI features of the box head, where objects are recognized. $\mathcal{L}_{\mathrm{xs}}$ uses the unlabeled
pairs, with the student on the strong view and the teacher on the weak view, which share their geometry. Queries of
labeled boxes come from the weak view and those of pseudo boxes from the strong view, and keys are teacher RoI
features averaged over both views. To keep the detection loss dominant, each weight is capped as
$w\leftarrow\min(w,\,r\,\mathcal{L}_{\mathrm{det}}/\mathcal{L}_{\mathrm{aux}})$, with loss values treated as
constants and $r=0.1$ for $\mathcal{L}_{\mathrm{xs}}$ and $0.2$ for $\mathcal{L}_{\mathrm{cls}}$. Both terms start
after the framework's burn-in.

\section{Experiments}
\subsection{Setup}
\textbf{Data.} FMB~\cite{fmb} has registered visible--IR urban scenes by day and night with 14 classes (13 in the
test set), and M3FD~\cite{m3fd} has 4{,}200 pairs with six object classes. Both are videos with near-identical
neighboring frames, so we hold out whole blocks of consecutive frames. On FMB, we keep the official 280-pair test set, cut 122 validation pairs out of the training
sequences as segments of matching length, and label 61 or 122 of the remaining 1{,}098 pairs (5\% or 10\%). M3FD
has no official split: we form test (800 images) and validation (390) blocks, remove the frames around them so that
the nearest training frame is 11 frames away, and label 285 training images (10\%). Each setting uses two labeled
splits.

\textbf{Protocol.} We report mIoU for segmentation and COCO AP and AP$_{50}$~\cite{coco} for detection. All design
choices were made on the validation split, and the test split was evaluated once per run with the final model (the
EMA teacher, where one exists). As detection varies between runs, Unbiased Teacher (UT) is run twice per split: independently (A) and as a control (B) that starts from the same burn-in checkpoint as a \method{} run and
differs from it only in that the two new weights are zero. \method{} is run from the checkpoints of A and B on
split~0 and from that of B on split~1.

\textbf{Implementation.} All frameworks use their official settings. UniMatch is trained for 80 epochs with batch
size 8 and $480$-pixel crops (476 for UniMatch~V2). UT uses Detectron2~\cite{detectron2} with a Faster
R-CNN~\cite{fasterrcnn} on a two-sensor ResNet-50 FPN: 15k iterations with a 3k burn-in, 8+8 images per batch, SGD
at a learning rate of 0.01, pseudo-label threshold 0.7 and EMA rate 0.9996. For \method{}, we use projection
dimension 128, EMA rate 0.99 (UniMatch) or 0.996 (UniMatch~V2), 512 keys per class queue, $\Lambda=0.8$ and
$\beta=1$; segmentation uses $\tau=0.5$, $w_{\mathrm{cls}}=0.1$, $w_{\mathrm{xs}}=0.5$, $\Psi=1$ and $\lambda\le1$
scaled by the running silhouette of the queries, and detection uses $\tau=0.2$, $w_{\mathrm{cls}}=w_{\mathrm{xs}}=0.5$
(capped as above), $\Psi=512$ and $\lambda$ rising linearly to 2~\cite{jcl}. Both weights are ramped up with a sigmoid
schedule (over the first epoch, or 1k iterations after the burn-in), and $w_{\mathrm{cls}}$ is also multiplied by a
cosine decay to zero. In three detection runs (\method{} from A on split~0; \method{} and control B on split~1),
gradients with norm above 10 were rescaled, on at most 0.3\% of the steps. MixPL~\cite{mixpl} uses its official code,
adapted by us to two-sensor input, on the same splits.

\subsection{Results}
\begin{table}[!t]\centering
\caption{Semantic segmentation on FMB: test mIoU (\%), mean over two labeled splits. Gains are computed before
rounding.}\label{tab:seg}\footnotesize
\begin{tabular}{@{}lccc@{}}\toprule
\hdr\textbf{Framework (labels)} & \textbf{baseline} & \textbf{+ \method{}} & \textbf{gain} \\\midrule
UniMatch~\cite{unimatch} (5\%) & 48.27 & \cellcolor{bestbg}\textbf{48.74} & \gain{+0.47} \\
UniMatch~\cite{unimatch} (10\%) & 52.51 & \cellcolor{bestbg}\textbf{53.15} & \gain{+0.64} \\
UniMatch V2~\cite{unimatchv2} (10\%) & 64.15 & \cellcolor{bestbg}\textbf{65.03} & \gain{+0.87} \\
\bottomrule\end{tabular}
\end{table}

\begin{table}[!t]\centering
\caption{Object detection on M3FD (10\% labels): test AP and AP$_{50}$ (\%). UT: mean of runs A and B per split;
\method{}: mean of two runs on split~0 and one on split~1; gains computed before rounding. Bottom: \method{} minus UT
for run pairs sharing a burn-in checkpoint (\checkmark) and for split~1's \method{} run vs.\ run A. Unshared split-0
pairs: $-0.40$\,/\,$+0.59$ (\method{} from B vs.\ A), $+0.77$\,/\,$+1.43$ (from A vs.\ B).}\label{tab:det}\footnotesize\setlength{\tabcolsep}{2.4pt}
\begin{tabular}{@{}lcccccc@{}}\toprule
\hdr & \multicolumn{2}{c}{\textbf{split 0}} & \multicolumn{2}{c}{\textbf{split 1}} & \multicolumn{2}{c}{\textbf{mean}} \\
\hdr\textbf{Method} & AP & AP$_{50}$ & AP & AP$_{50}$ & AP & AP$_{50}$ \\\midrule
MixPL~\cite{mixpl} & 17.20 & 34.90 & 15.40 & 33.20 & 16.30 & 34.05 \\
Unbiased Teacher~\cite{ubteacher} & 20.20 & 39.96 & 18.21 & 37.05 & 19.21 & 38.50 \\
\rowcolor{oursbg}\quad + \method{} & \textbf{20.39} & \textbf{40.98} & \textbf{18.54} & \textbf{37.75} & \cellcolor{bestbg}\textbf{19.46} & \cellcolor{bestbg}\textbf{39.36} \\
\quad gain & \gain{0.19} & \gain{1.01} & \gain{0.33} & \gain{0.70} & \gain{0.26} & \gain{0.86} \\\midrule
\multicolumn{7}{@{}l}{\emph{Paired comparisons, $\Delta$AP / $\Delta$AP$_{50}$ (shared burn-in checkpoint: \checkmark)}}\\
\multicolumn{3}{@{}l}{split 0, vs.\ UT run A \checkmark} & \multicolumn{4}{l}{\gain{+0.30} / \gain{+0.61}}\\
\multicolumn{3}{@{}l}{split 0, vs.\ UT run B \checkmark} & \multicolumn{4}{l}{\gain{+0.08} / \gain{+1.42}}\\
\multicolumn{3}{@{}l}{split 1, vs.\ UT run A} & \multicolumn{4}{l}{\gain{+0.60} / \gain{+1.05}}\\
\multicolumn{3}{@{}l}{split 1, vs.\ UT run B \checkmark} & \multicolumn{4}{l}{\gain{+0.05} / \gain{+0.35}}\\
\bottomrule\end{tabular}
\end{table}

\begin{figure*}[t]\centering
\includegraphics[width=\textwidth]{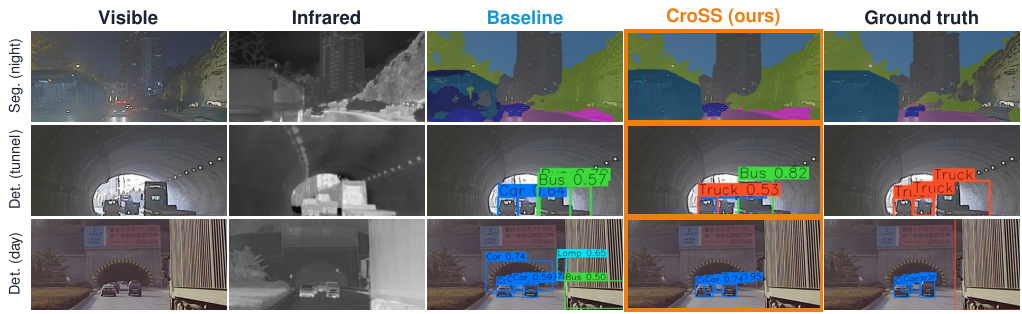}
\caption{Held-out test frames, split~1: FMB segmentation with UniMatch~V2 (top) and M3FD detection with Unbiased
Teacher (middle, bottom; detections with score $\geq0.5$). The examples illustrate typical differences; every test
frame can be compared on the project page.}
\label{fig:qual}
\end{figure*}

\textbf{Segmentation.} Table~\ref{tab:seg} shows that \method{} improves both frameworks in all three settings: by
$+0.47$ and $+0.64$ mIoU for UniMatch with 5\% and 10\% of the labels, and by $\mathbf{+0.87}$ mIoU for the
stronger UniMatch~V2, reaching \textbf{65.03 mIoU} with 10\% of the labels. It also beats the baseline in five of the six individual splits. Fig.~\ref{fig:qual} (top) shows an
example: at night, the baseline breaks a bus into fragments of several classes, whereas \method{} segments it as a
single object.

\textbf{Detection.} Table~\ref{tab:det} shows that \method{} improves UT on both splits, by $+0.26$ AP and
$\mathbf{+0.86}$ AP$_{50}$ on average. The paired comparisons are the more controlled test: in all four, \method{} is better in both
metrics, including the three pairs that start from an identical burn-in checkpoint and differ only in the two loss
weights. The gain is largest in AP$_{50}$, i.e., in
finding and correctly classifying objects. In Fig.~\ref{fig:qual}, \method{} recognizes the nearer truck in the tunnel, which the baseline takes
for a car (both call the farther truck a bus), and in daylight it avoids two false detections on the side of a truck
that neither method detects. MixPL, as adapted, stays below UT.

\subsection{Contribution of each term}
\begin{table}[!t]\centering
\caption{Contribution of each term on FMB (UniMatch): test mIoU (\%), mean over two splits, with the gain over
the baseline (computed before rounding).}\label{tab:abl}\footnotesize
\begin{tabular}{@{}lcc@{}}\toprule
\hdr & \textbf{5\% labels} & \textbf{10\% labels} \\\midrule
UniMatch baseline & 48.27 & 52.51 \\
+ class-level contrast & 48.81 \gain{+0.53} & 52.68 \gain{+0.17} \\
\rowcolor{oursbg}+ cross-sensor prediction (new) & \cellcolor{bestbg}\textbf{49.11} \gain{+0.83} & 53.10 \gain{+0.59} \\
+ both (\method{}) & 48.74 \gain{+0.47} & \cellcolor{bestbg}\textbf{53.15} \gain{+0.64} \\
\bottomrule\end{tabular}
\end{table}

Table~\ref{tab:abl} isolates the two terms. Each improves UniMatch on its own at both label ratios, and cross-sensor
prediction is the stronger one: it adds $+0.83$ mIoU with only 61 labeled pairs and $+0.59$ with 122, against
$+0.53$ and $+0.17$ for the class term. With 61 labeled pairs, this is \textbf{about a fifth} of the $+4.24$ mIoU that
doubling the labels brings to the baseline, obtained without a single extra annotation. With 10\% of the
labels the combination is the best variant, but with 5\% it falls below either term alone, so we recommend
cross-sensor prediction on its own when labels are very scarce.

\begin{figure}[t]\centering
\includegraphics[width=0.62\textwidth]{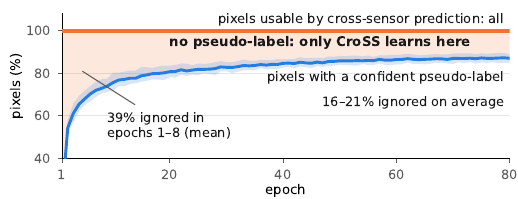}
\caption{Pixels of unlabeled FMB images with a confident pseudo-label ($\geq0.95$) per epoch, from the training logs (blue: mean of
three settings; band: range). Shaded pixels get no task-loss gradient; only CroSS learns from them.}
\label{fig:mask}
\end{figure}

\textbf{Pseudo-label coverage.} Averaged over training (Fig.~\ref{fig:mask}), the confidence threshold rejects
16--21\% of the pixels in unlabeled images; it rejects 36--42\% in the first eight epochs and still 11--15\% in the last
eight. The task loss gives these pixels no gradient, whereas $\mathcal{L}_{\mathrm{xs}}$ is applied at sampled
locations regardless of confidence. Coverage barely changes with \method{} (81.3$\to$82.3\%, 79.4$\to$79.8\%, 84.3$\to$84.0\%), so its gains come
from its own cross-sensor signal, not from more pseudo-labels (Section~\ref{sec:theory}).

\section{Conclusion}
The registration between visible and IR sensors is itself a source of supervision. By predicting each sensor's
teacher features from the other's, \method{} obtains a dense, label-free signal that does not depend on pseudo-label
confidence, and it improves three semi-supervised frameworks on segmentation and detection at no inference cost. Our
evaluation covers one benchmark per task and two labeled splits per setting; further benchmarks and sensor pairs,
such as depth or event cameras, are future work. Code, logs and a demo of every test frame are linked in footnote~1.

\bibliographystyle{IEEEtran}
\bibliography{refs}
\end{document}